\documentclass[letterpaper, 10 pt, conference]{ieeeconf}

\newcommand{\DOTSArxivAuthors}{%
  \hypersetup{pdfauthor={Haecheol Park, Hyunho Noh, Jaehong Kim, Kamin Lee, Hyoeun Kim, Beomjoon Kim}}%
  \author{%
    Haecheol Park$^{1*}$, Hyunho Noh$^{1*}$, Jaehong Kim$^{2}$,
    Kamin Lee$^{2}$, Hyoeun Kim$^{2}$, and Beomjoon Kim$^{1\dagger}$%
    \thanks{$^{*}$\,Equal contribution.\quad $^{\dagger}$\,Corresponding author.}%
    \thanks{$^{1}$Graduate School of AI, KAIST, Republic of Korea.\newline
      \hspace*{1em}\mbox{$\{$haecheol.park, hyunho.noh, beomjoon.kim$\}$@kaist.ac.kr}}%
    \thanks{$^{2}$LG Electronics, Seoul, Republic of Korea.\newline
      \hspace*{1em}\mbox{$\{$jaehong02.kim, kamin.lee, hyoeun9.kim$\}$@lge.com}}%
    \thanks{This work has been submitted to the IEEE for possible publication. Copyright may be transferred without notice, after which this version may no longer be accessible.}%
  }%
}

\IEEEoverridecommandlockouts
\usepackage{amsmath,amssymb}
\usepackage{graphicx}
\usepackage{booktabs}
\usepackage{float}
\usepackage{cite}
\usepackage{url}
\usepackage{xcolor}
\usepackage{balance}
\usepackage[hidelinks,implicit=false]{hyperref}

\makeatletter
\newcommand{\inlinecaption}[1]{\def\@captype{#1}\caption}
\makeatother

\title{\LARGE \bf
DOTS: Demonstration-Guided Humanoid Obstacle Course Traversal from Single-Obstacle Motions
}
\DOTSArxivAuthors

\IEEEaftertitletext{\vspace{-8pt}\begin{minipage}{\textwidth}
\centering
\includegraphics[width=\textwidth,trim=0 170bp 0 200bp,clip]{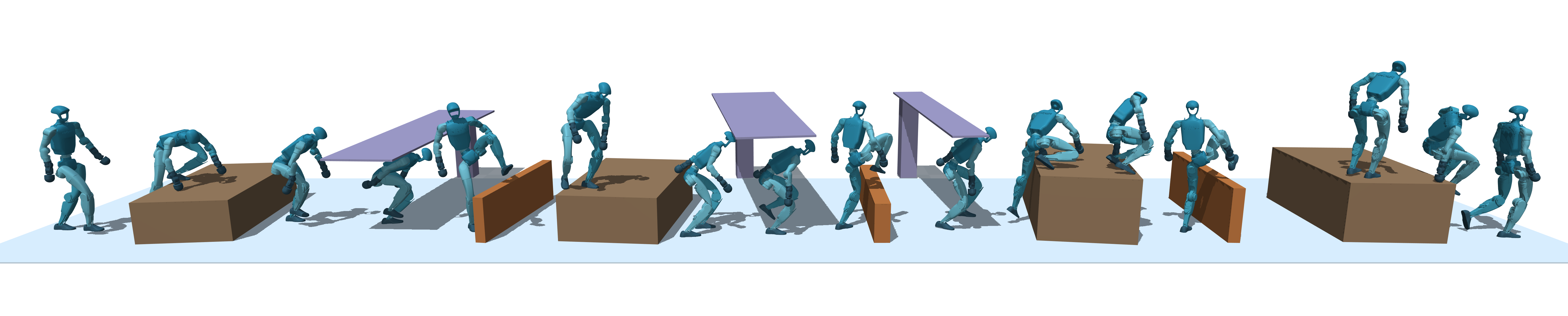}
\inlinecaption{figure}{Successive poses of a Unitree G1 traversing a simulated ten-obstacle course using a single whole-body policy learned by DOTS. Using only five human motion clips totaling 23.3\,s, showing walking and individual obstacle maneuvers at one geometry per maneuver, DOTS learns geometry adaptation and transitions between obstacles without generating additional reference motions. Videos are available at {\color[HTML]{005A9C}\urlstyle{same}\protect\url{https://dots-humanoid.pages.dev/}}.}
\label{fig:teaser}
\end{minipage}
\par\vspace{\textfloatsep}
}

\begin{document}
\maketitle
\thispagestyle{empty}
\pagestyle{empty}
\raggedbottom
\setcounter{dbltopnumber}{1}
\setcounter{topnumber}{1}

\begin{abstract}
Humanoid robots need to adapt and connect whole-body movements to traverse a sequence of obstacles in environments designed for humans.
To learn these movements, existing methods use reinforcement learning to track human reference motions. However, the demonstrated movements may no longer be appropriate when obstacle geometries or arrangements change. In such cases, tracking-based methods often require additional motion data that are difficult to generate or labor-intensive to collect.
We present DOTS, which learns to adapt and connect whole-body movements from a small set of human motion clips without additional data collection or augmentation. The clips demonstrate each maneuver at a single obstacle geometry and contain no examples of transitions between obstacles.
To learn these transitions and adapt each maneuver to new geometries, DOTS trains a single policy via off-policy reinforcement learning, using the clips to guide exploration and encourage humanlike motion without requiring the policy to track a fixed trajectory.
We compare DOTS with three state-of-the-art baselines, all using the same five human motion clips retargeted to the Unitree G1 as source data.
On simulated ten-obstacle courses with geometries and arrangements not covered by these clips, DOTS achieves a success rate of 91.57\%, compared with near-zero success rates for the baselines.
This result shows that DOTS can reliably adapt maneuvers to new geometries and connect them in sequence even when each maneuver is demonstrated separately.
\end{abstract}

\section{INTRODUCTION}
\label{sec:introduction}

For humanoid robots to navigate environments designed for humans, their mobility must extend beyond walking on unobstructed ground~\cite{zhuang2025parkour}. Traversing obstacles such as barriers, low passages, and raised platforms often requires the coordinated use of the arms, legs, and torso as shown in Fig.~\ref{fig:teaser}. Even for the same type of obstacle, variations in its geometry may require the robot to adjust its body posture, where it places its hands and feet, and when it initiates a movement. Moreover, when multiple obstacles are encountered in close succession, the robot must adapt how it transitions between movements according to the order and spacing of the obstacles.

A common approach to learning these movements is to use reinforcement learning (RL) to track human reference motions~\cite{peng2018deepmimic,zhuang2026deepwholebodyparkour,zhang2026mgmt,wu2026php,chen2026llp}. However, a reference motion recorded for a particular obstacle or sequence of obstacles may no longer be appropriate when obstacle geometry or arrangement changes, and obtaining such reference motions for diverse obstacle configurations is expensive. Alternatively, we can augment existing motions for different obstacle geometries. However, doing so requires determining appropriate contacts and avoiding unintended collisions~\cite{zhang2026mgmt,chen2026llp,yang2025omniretarget}. When composing motions, we must also ensure that transitions between maneuvers, such as stepping down from a box and then ducking under a low ceiling, are physically feasible~\cite{liu2012terrain,wu2026php}.

Our goal is to learn how to adapt movements to varying obstacle geometries and transition between successive obstacles given only a small set of human motion clips using RL, rather than augmenting or composing new reference motions. The clips provide examples of walking and individual obstacle maneuvers, but cover only one geometry per obstacle maneuver and contain no examples of transitions between obstacles. To learn the movements missing from the clips, we train a single whole-body policy on diverse obstacle courses, using the robot's own experience.

A naive approach is to reward the robot for reaching a destination beyond the obstacles and let it discover the necessary movements on its own. This has two problems. First, exploration is difficult~\cite{vecerik2017leveraging,zhang2025wococo}. Climbing onto a high platform, for instance, requires a coordinated sequence of hand and foot contacts that is difficult to discover through trial and error in a high-dimensional action space~\cite{wang2026apex}. Second, rewarding task completion alone does not specify how the robot should move. Manually designing rewards to guide the diverse movements required to traverse different obstacles can be labor-intensive.

To address these challenges, we present DOTS, which uses a small set of human motion clips to guide exploration and reduce the need for manual reward design. To facilitate exploration, we add successful executions of obstacle traversal motions to the replay buffer, alongside the policy’s own experience, using off-policy RL to learn from both~\cite{vecerik2017leveraging}. We obtain the former by recording state–action trajectories from successful executions of motion tracking policies. We also learn a style reward~\cite{peng2021amp,escontrela2022amp} from the same trajectories to impose the style of the demonstrated motions. To capture the diversity of the demonstrated movements with a single reward function, we train a diffusion model~\cite{ho2020ddpm,mu2026smp} and derive the style reward from it, keeping the model fixed during traversal policy learning.

To learn geometry adaptation and transitions between obstacles, we train a single traversal policy on increasingly diverse obstacle courses. The policy observes local terrain and receives a goal reward for reaching a destination within a time limit. This reward depends partly on the robot’s distance to the destination during the episode’s final steps~\cite{rudin2022advanced}. However, we can compute it only for the policy’s online experience, since demonstrations of individual movements, recorded independently of the training courses, provide neither the distance to the destination nor the remaining episode time. We therefore introduce reward-selective demonstration replay (RSDR) to learn goal-reaching returns only from the policy’s own experience, while learning style and regularization returns from both sources.

We demonstrate the effectiveness of our framework by comparing it with three state-of-the-art obstacle traversal methods, all starting from the same five human motion clips retargeted to the Unitree G1. Under this limited-data regime, DOTS uses RL to learn how to adapt to obstacle variations and transition between successive obstacles, while the evaluated state-of-the-art tracking-based approaches fail to achieve both capabilities reliably despite motion augmentation (Table~\ref{tab:intro_capabilities}). The resulting policy completes 91.57\% of simulated ten-obstacle courses with randomized geometries and spacing not covered by these clips. Ablation studies further show that demonstrations facilitate exploration and the learned style reward improves similarity to the demonstrated movements, while RSDR yields higher and more stable traversal success rates during training.

\begin{table}[t]
\caption{Traversal capabilities with limited human motion data.}
\label{tab:intro_capabilities}
\centering
\footnotesize
\newcommand{\capabilitysymbol}[2][1.3]{\vcenter{\hbox{\resizebox*{!}{#1ex}{$#2$}}}}
\begin{tabular}{lcc}
\toprule
Method & \shortstack{Geometry\\adaptation} & \shortstack{Transitions\\between motions} \\
\midrule
MGMT~\cite{zhang2026mgmt} & \textcolor[HTML]{C58A24}{$\capabilitysymbol[1.7]{\triangle}$} {\color{gray}$(\capabilitysymbol{\bigcirc})$} & \textcolor[HTML]{BA4848}{$\capabilitysymbol[1.85]{\times}$} {\color{gray}$(\capabilitysymbol{\bigcirc})$} \\
PHP~\cite{wu2026php} & \textcolor[HTML]{BA4848}{$\capabilitysymbol[1.85]{\times}$} {\color{gray}$(\capabilitysymbol[1.85]{\times})$} & \textcolor[HTML]{C58A24}{$\capabilitysymbol[1.7]{\triangle}$} {\color{gray}$(\capabilitysymbol{\bigcirc})$} \\
GfR~\cite{wang2026generalizing} & \textcolor[HTML]{21834D}{$\capabilitysymbol{\bigcirc}$} {\color{gray}$(\capabilitysymbol{\bigcirc})$} & \textcolor[HTML]{C58A24}{$\capabilitysymbol[1.7]{\triangle}$} {\color{gray}$(\capabilitysymbol[1.7]{\triangle})$} \\
\textbf{Ours} & \textcolor[HTML]{21834D}{$\capabilitysymbol{\bigcirc}$} & \textcolor[HTML]{21834D}{$\capabilitysymbol{\bigcirc}$} \\
\bottomrule
\end{tabular}

\smallskip
\parbox{\columnwidth}{\scriptsize $\bigcirc$: reliable; $\triangle$: limited; $\times$: not established. Symbols outside parentheses summarize our experimental results (Sec.~\ref{sec:exp_comparison}), while those in parentheses reflect the capabilities reported in the original studies under their respective motion-data settings.}
\end{table}

\begin{figure*}[!t]
\centering
\setlength{\abovecaptionskip}{\textfloatsep}
\includegraphics[width=\textwidth]{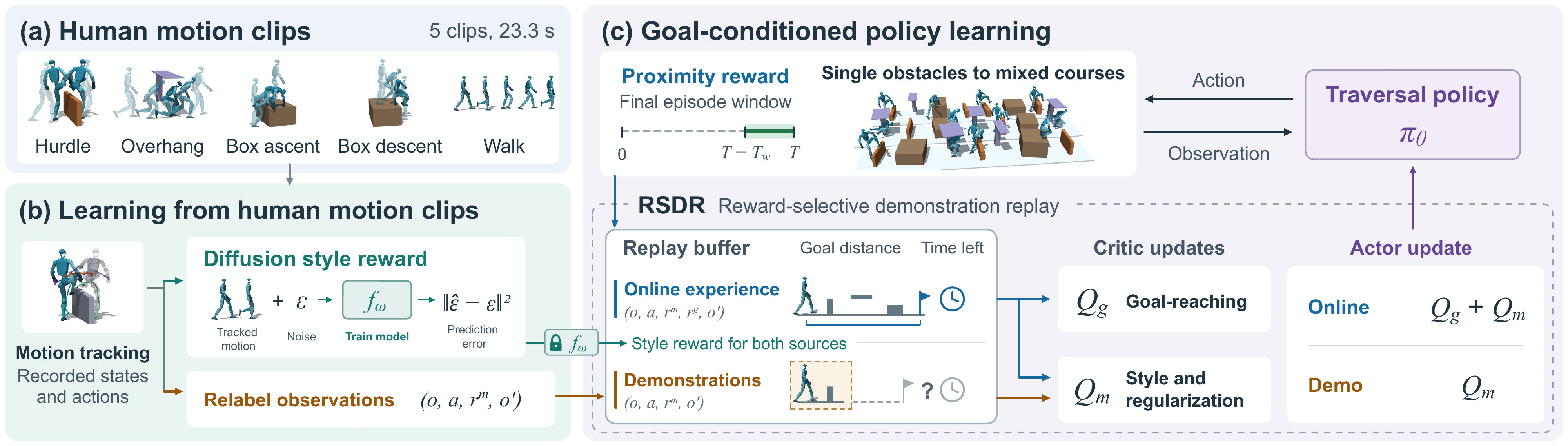}
\caption{Overview of DOTS. (a) Retargeted human motion clips show walking and individual obstacle maneuvers. (b) Motion-tracking rollouts provide trajectories for constructing demonstrations and learning the diffusion-based style reward. (c) The traversal policy learns on increasingly diverse obstacle courses, with proximity to the destination rewarded near the end of each episode. RSDR updates $Q_g$ and $Q_m$ from online experience and only $Q_m$ from demonstrations.}
\label{fig:method}
\end{figure*}
\section{RELATED WORK}
\label{sec:related}

{\bf Motion tracking approaches for obstacle traversal.} When only a small set of human motion clips is available, a central challenge in obstacle traversal is how to learn the movements required for obstacle configurations not covered by those clips. Many existing tracking-based approaches address this problem by constructing additional reference motions~\cite{wu2026php,yang2025omniretarget,xu2025parc,zhang2026mgmt,chen2026llp,ma2026passage,olkin2026gti}.

PHP~\cite{wu2026php} uses motion matching to connect a variety of walking and running motions to the beginning and end of individual obstacle maneuvers, producing longer reference trajectories for policy learning. However, a limited motion dataset may lack the variety of locomotion and obstacle traversal motions needed to construct suitable transitions for different obstacle spacings. Rather than composing existing motions, PARC~\cite{xu2025parc} augments a small motion dataset using a diffusion model to generate motions for new terrains and a physics-based tracker to correct them. Repeatedly training both models makes this process computationally demanding. MGMT~\cite{zhang2026mgmt} adapts this generation-and-tracking framework to humanoid robots, training a motion generator on motions augmented for different obstacle geometries to provide terrain-conditioned reference motions online. However, MGMT's geometry augmentation does not by itself provide examples of transitions between maneuvers demonstrated separately. The subsequent RL fine-tuning stage updates only the tracking policy, so MGMT still relies on the pretrained generator to produce suitable reference motions for transitions not covered by its training data.

Rather than constructing additional reference motions, RL can also be used to learn the adaptations and transitions required for new obstacle configurations~\cite{wang2026hil,he2026acp,wang2026generalizing,chen2026llp}. HIL~\cite{wang2026hil}, for example, combines motion tracking for individual maneuvers with goal-driven RL for obstacle course traversal, using adversarial imitation to encourage natural transitions between maneuvers and adaptation to new obstacle configurations. Yet such adversarial training can be difficult to stabilize and tune for physical robots. GfR~\cite{wang2026generalizing} therefore adopts a similar joint training approach, combining motion tracking and goal-driven RL without adversarial imitation. For successive obstacle traversal, however, GfR uses a state machine to connect separately trained skills, so successfully completing one maneuver does not guarantee that the robot is in a suitable posture or position for the next. LLP~\cite{chen2026llp} instead distills individually trained skills into a single policy and fine-tunes it through RL to learn transitions between skills. Learning the skills themselves, however, requires reference motions augmented for different obstacle geometries. The repeated training of motion-tracking policies for this augmentation, together with RL fine-tuning, makes training computationally demanding. In DOTS, we learn both geometry adaptation and transitions through RL, avoiding the additional data preparation and training needed to augment or compose reference motions. Specifically, we train a single policy on increasingly diverse obstacle courses, using a small set of human motion clips to guide learning without an auxiliary motion-tracking task.

{\bf Learning motion styles rather than joint-level tracking.} Although the available human motion clips may not provide suitable reference trajectories for new obstacle configurations, they can still serve as examples of the style in which the robot should move~\cite{sun2026terrain,wang2026afp}. Adversarial Motion Priors (AMP)~\cite{peng2021amp} learn style rewards from such motion clips, allowing policies to learn and combine movements without explicit motion selection or sequencing. Learned style rewards have also been shown to reduce the need for manual reward design in robot locomotion~\cite{escontrela2022amp}. However, AMP learns the style reward alongside the policy and is susceptible to mode collapse, in which the policy may imitate only a subset of the movements in the dataset~\cite{peng2021amp,wang2026hil}. Score-Matching Motion Priors (SMP)~\cite{mu2026smp} instead derive style rewards from diffusion models trained on motion data independently of the policy. We adopt SMP to capture diverse movements with a single style reward and provide a consistent reward for both demonstrations and online experience throughout training.

{\bf Guiding exploration with demonstrations in RL.} Even with a learned style reward, discovering the actions needed to traverse complex obstacles remains challenging. To guide this exploration, successful robot trajectories can be used as demonstrations alongside online experience in off-policy RL~\cite{vecerik2017leveraging,ball2023rlpd,schuck2026learning}. MPC-Injection~\cite{xing2026mpc}, for example, uses experience collected by a controller solving the same task as the policy being trained.

Our demonstrations, however, show individual movements rather than traversal of an entire obstacle course. They allow us to compute style and regularization rewards directly but lack the distance to the destination and remaining episode time needed to compute the goal reward. Prior work enables value function learning from data with missing rewards by assigning zero rewards~\cite{yu2022unlabeled} or estimating rewards using a model trained on online experience~\cite{li2023unlabeled}. However, learning goal-reaching returns with either approach would still necessarily require us to assume the distance to the destination and the remaining episode time. Rather than assigning or estimating the missing goal reward while also supplying the missing context, our reward-selective demonstration replay (RSDR) builds on value function decomposition~\cite{macglashan2022decomposition} to learn goal-reaching returns only from online experience, while learning style and regularization returns from both sources.

\begingroup
\setlength{\abovedisplayskip}{3.5pt minus 1.5pt}
\setlength{\belowdisplayskip}{\abovedisplayskip}
\setlength{\abovedisplayshortskip}{\abovedisplayskip}
\setlength{\belowdisplayshortskip}{\abovedisplayskip}
\widowpenalty=0
\section{METHOD}
\label{sec:method}

Our goal is to train a single whole-body policy that enables a humanoid robot to traverse a sequence of obstacles and reach a destination within a time limit.
The task does not prescribe the body posture, contact sequence, or movement speed required to traverse individual obstacles.
For training, we assume access to a robot simulator, a small set of human motion clips retargeted to the robot, and the ground and obstacle geometry for each clip.
The clips show walking and individual obstacle maneuvers, with only one geometry per maneuver and no transitions between obstacles (Fig.~\ref{fig:method}(a)).

To learn how to traverse obstacles in configurations not covered by these clips, we train the policy on increasingly diverse courses using off-policy RL.
We guide exploration by adding demonstrations to the replay buffer alongside the policy’s own experience.
To construct these demonstrations, we record successful rollouts of motion-tracking policies in simulation (Fig.~\ref{fig:method}(b)).
From the same rollouts, we learn a diffusion-based style reward, which we keep fixed and combine with rewards for goal reaching and stable control.
Since the goal reward cannot be computed from demonstrations, RSDR learns goal-reaching returns only from online experience, while learning style and regularization returns from both sources (Fig.~\ref{fig:method}(c)).

\subsection{Goal-Conditioned Reinforcement Learning}
\label{sec:method_rl}

At each control step $t$, the traversal policy receives an observation $o_t$ describing the robot’s state, the goal direction, and the local terrain (Table~\ref{tab:method_obs}).
We represent the terrain using two elevation maps, one for the upper surfaces of ground-connected structures and the other for the lower surfaces of overhead structures.
Given $o_t$, the policy $\pi_\theta(a_t\mid o_t)$ outputs an action $a_t$ specifying joint position offsets from a nominal configuration.
We convert these offsets into joint position targets for PD control.

We train the policy using FastSAC~\cite{seo2025fasttd3}, an off-policy reinforcement learning algorithm based on soft actor-critic (SAC)~\cite{haarnoja2018sac}. To reach the destination while encouraging movements similar to those demonstrated and maintaining stable control, we combine three reward components: a goal-reaching reward $r_t^g$, a learned style reward $r_t^s$, and a regularization reward $r_t^{\mathrm{reg}}$.
\begin{equation}
r_t=w_g r_t^g+w_s r_t^s+w_{\mathrm{reg}}r_t^{\mathrm{reg}}
\label{eq:method_reward}
\end{equation}
where $w_g$, $w_s$, and $w_{\mathrm{reg}}$ are the corresponding reward weights. The regularization terms encourage smooth control and penalize excessive joint motion, joint-limit violations, and undesirable body contacts.

The goal-reaching reward depends on the horizontal distance $d_t=\|\mathbf p_t-\mathbf g\|_2$ from the robot's base position $\mathbf p_t$ to the destination $\mathbf g$.
This distance may decrease more slowly or even increase briefly as the robot traverses an obstacle.
We therefore follow Rudin et al.~\cite{rudin2022advanced} and reward proximity to the destination during the final $T_w$ control steps of each $T$-step episode without prescribing a velocity.

We use two proximity rewards with different distance scales. The broad proximity reward encourages the robot to approach the goal region ($d_t\leq d_{\mathrm{tol}}$) and assigns the maximum reward within it. The tight proximity reward encourages the robot to approach the destination itself. Both rewards are defined as
\begin{equation}
r_t^k=
\begin{cases}
\displaystyle\frac{1}{1+\mathbf{1}[d_{t+1}>\delta_k](d_{t+1}/\sigma_k)^2},
&t\geq T-T_w,\\
0,&\text{otherwise},
\end{cases}
\label{eq:method_broad}
\end{equation}
where $k\in\{\mathrm{broad},\mathrm{tight}\}$ denotes the two proximity rewards, with distance scales $\sigma_{\mathrm{broad}}>\sigma_{\mathrm{tight}}$ and tolerances $\delta_{\mathrm{broad}}=d_{\mathrm{tol}}$ and $\delta_{\mathrm{tight}}=0$. Here, $\mathbf{1}[\cdot]$ denotes the indicator function.

To discourage prolonged stagnation before reaching the goal region, we penalize insufficient progress toward the destination. We measure progress over the preceding $T_p$ control steps as the reduction in distance to the destination, $\Delta d_t=d_{\max(0,t+1-T_p)}-d_{t+1}$, and define the progress penalty as
\begin{equation}
r_t^{\mathrm{progress}}=
\begin{cases}
\max(0,1-\Delta d_t/d_{\min}),
&d_{t+1}>d_{\mathrm{tol}},\\
0,&\text{otherwise},
\end{cases}
\label{eq:method_progress}
\end{equation}
where $d_{\min}$ is the minimum desired progress over the window. Combining these terms gives the goal-reaching reward \mbox{$r_t^g=r_t^{\mathrm{broad}}+\lambda_{\mathrm{tight}}r_t^{\mathrm{tight}}-\lambda_{\mathrm{progress}}r_t^{\mathrm{progress}}$}, where $\lambda_{\mathrm{tight}}$ and $\lambda_{\mathrm{progress}}$ are the weights for the tight proximity reward and progress penalty, respectively. This reward encourages timely arrival while allowing the policy to determine the instantaneous speed and direction of movement needed to traverse obstacles.

\subsection{Learning from Human Motion Clips}
\label{sec:method_guidance}

To use the human motion clips as a source of experience for off-policy RL, we train and run motion-tracking policies in simulation with the corresponding obstacles.
We retain one successful state--action trajectory per clip.
We use these trajectories and their left--right mirrored counterparts to construct demonstrations for the replay buffer and learn the style reward.

\label{sec:method_prior}
To learn the style reward, we follow SMP~\cite{mu2026smp} and train a diffusion model on short motion sequences extracted from these trajectories. Each sequence consists of $H$ consecutive frames containing joint positions, key-body positions, base linear and angular velocities, and body contact information. The model learns to reconstruct these sequences from corrupted inputs.

We keep the diffusion model fixed during policy learning. For each motion sequence $\mathbf{x}_t$ from demonstrations or policy rollouts, we compare the noise $\boldsymbol\epsilon_i$ injected at each of $L$ levels with the model's prediction $\hat{\boldsymbol\epsilon}_i$. Since motions resembling the training data are expected to yield smaller errors, we define the style reward as
\begin{equation}
r_t^s=\exp\Bigl(-\frac{e_\omega(\mathbf{x}_t)}{\kappa}\Bigr),\;
e_\omega(\mathbf{x}_t)=\frac{1}{L}\sum_{i=1}^{L}\nu_i
\|\boldsymbol\epsilon_i-\hat{\boldsymbol\epsilon}_i\|_2^2,
\label{eq:method_smp}
\end{equation}
where $\nu_i$ weights the squared error at noise level $i$ and $\kappa$ controls sensitivity to reconstruction error.

To construct demonstrations from the recorded state--action trajectories, we reconstruct the observations and rewards according to the task defined in Sec.~\ref{sec:method_rl} while preserving the recorded robot states and actions. We assign a destination direction based on the direction of traversal and compute the style and regularization rewards from these trajectories. Their weighted sum is $r_t^m=w_s r_t^s+w_{\mathrm{reg}}r_t^{\mathrm{reg}}$.

The resulting demonstrations consist of transitions $(o_t,a_t,r_t^m,o_{t+1})$, where $o_t$ and $o_{t+1}$ are the reconstructed observations before and after executing action $a_t$. These transitions provide examples of successful traversal of individual obstacles and are stored in the replay buffer alongside the traversal policy’s own experience.

\subsection{Reward-Selective Demonstration Replay}
\label{sec:method_sacfd}

To train a critic on demonstrations and online experience using the combined reward $r_t=w_g r_t^g+r_t^m$, we would need both terms for each transition. We can compute $r_t^m$ for both sources, but computing $r_t^g$ requires the distance to the destination and the remaining episode time. While online transitions provide both quantities, neither can be inferred from our demonstrations because each movement is recorded independently of a training episode. To use demonstrations without specifying these quantities, RSDR learns the return for $r_t^m$ from both sources and the return for $w_g r_t^g$ from online experience alone.

\looseness=1
We estimate these returns with two critic heads, a goal-reaching head $Q_g$ for $w_g r_t^g$ and a style and regularization head $Q_m$ for $r_t^m$. Both heads share a network backbone and receive the policy observations and actions. Only $Q_g$ additionally receives the distance to the destination and the remaining episode time, so that $Q_m$ depends only on inputs available in both sources \mbox{of experience.}

We train $Q_m$ on transitions sampled from the full replay buffer $\mathcal D$, to which we continually add demonstration transitions alongside experience collected by the traversal policy. For $Q_g$, we sample only from its online subset $\mathcal D_{\mathrm{online}}$. The resulting critic loss is
\begin{equation}
\mathcal L_Q=
\mathbb E_{\zeta\sim\mathcal D}
[\ell_m(\zeta)]
+
\mathbb E_{\zeta\sim\mathcal D_{\mathrm{online}}}
[\ell_g(\zeta)]
\label{eq:method_critic}
\end{equation}
\looseness=1
where $\ell_m$ and $\ell_g$ are the respective critic losses and $\zeta$ denotes a sampled transition. The two heads use separate discount factors, $\gamma_g$ for $Q_g$ and $\gamma_m$ for $Q_m$. The goal-reaching head estimates a finite-horizon return, while the style and regularization head bootstraps at episode \mbox{time limits.}

\begin{table}[t]
\centering
\caption{Observation spaces and critic head optimization.}
\label{tab:method_obs}
\label{tab:method_critic}
\footnotesize
\setlength{\tabcolsep}{2.5pt}
\begin{tabular}{@{}p{0.48\columnwidth}rccc@{}}
\toprule
Observation & Dim. & Actor & $Q_g$ & $Q_m$ \\
\midrule
Proprioception & 97 & $\checkmark$ & $\checkmark$ & $\checkmark$ \\
Body contacts & 31 & $\checkmark$ & $\checkmark$ & $\checkmark$ \\
Hand and foot positions & 12 & $\checkmark$ & $\checkmark$ & $\checkmark$ \\
Body-to-terrain heights & 31 & $\checkmark$ & $\checkmark$ & $\checkmark$ \\
Floor and ceiling elevation maps & 234 & $\checkmark$ & $\checkmark$ & $\checkmark$ \\
Obstacle edge proximity & 1 & $\checkmark$ & $\checkmark$ & $\checkmark$ \\
Goal direction and heading error & 3 & $\checkmark$ & $\checkmark$ & $\checkmark$ \\
Time at low speed & 1 & $\checkmark$ & $\checkmark$ & $\checkmark$ \\
Distance to destination & 1 & -- & $\checkmark$ & -- \\
Remaining episode time & 1 & -- & $\checkmark$ & -- \\
\midrule
\textbf{Total} & & \textbf{410} & \textbf{412} & \textbf{410} \\
\midrule
\multicolumn{3}{@{}l}{\textbf{Critic head optimization}} & $Q_g$ & $Q_m$ \\
\midrule
\multicolumn{3}{@{}l}{Reward} & $w_g r_t^g$ & $r_t^m$ \\
\multicolumn{3}{@{}l}{Online experience} & $\checkmark$ & $\checkmark$ \\
\multicolumn{3}{@{}l}{Demonstrations} & -- & $\checkmark$ \\
\multicolumn{3}{@{}l}{Bootstrap at time limit} & -- & $\checkmark$ \\
\bottomrule
\end{tabular}
\par\smallskip
\parbox{0.98\columnwidth}{\scriptsize
Proprioception includes base height, base linear and angular velocities,
projected gravity, joint positions and velocities, and the previous action.
$Q_g$ and $Q_m$ denote the critic heads introduced in
Sec.~\ref{sec:method_sacfd}.}
\end{table}

While critic updates use the actions recorded in the replay buffer, actor updates use actions sampled from the current traversal policy given the stored observations. In RSDR, the source of the observation determines which critic heads we use to optimize the policy. The resulting action value in the SAC actor objective is
\begin{equation}
Q_{\mathrm{actor}}=
\begin{cases}
Q_g+Q_m,&\text{online samples},\\
Q_m,&\text{demonstration samples}.
\end{cases}
\label{eq:method_actor}
\end{equation}

\begin{table*}[!t]
\centering
\caption{Motion data and success rates across reference and randomized courses}
\label{tab:new_comparison}
\footnotesize
\setlength{\tabcolsep}{1.25pt}
\renewcommand{\arraystretch}{1.12}
\newcommand{\comparisonsmall}{\fontsize{6}{7}\selectfont}
\newcommand{\comparisonstat}[2]{\mbox{\scriptsize #1\,{\comparisonsmall $\pm$#2}}}
\newcommand{\comparisoncount}[2]{\mbox{\comparisonsmall (#1$\pm$#2)}}
\begin{tabular*}{\textwidth}{@{\extracolsep{\fill}}lr*{8}{r}@{}}
\toprule
\multicolumn{2}{@{}l}{\textbf{Geometry type}} & \multicolumn{4}{c}{\textbf{Reference}} & \multicolumn{4}{c}{\textbf{Randomized}} \\
\cmidrule(r){1-2}\cmidrule(lr){3-6}\cmidrule(l){7-10}
\multicolumn{2}{@{}l}{Number of obstacles} & \multicolumn{3}{c}{$N=1$} & \multicolumn{1}{c}{$N=2$} & \multicolumn{3}{c}{$N=1$} & \multicolumn{1}{c}{$N=10$} \\
\cmidrule(r){1-2}\cmidrule(lr){3-5}\cmidrule(lr){6-6}\cmidrule(lr){7-9}\cmidrule(l){10-10}
Method & \multicolumn{1}{c}{Training data (s)} & \multicolumn{1}{c}{Hurdle} & \multicolumn{1}{c}{Overhang} & \multicolumn{1}{c}{Box} & \multicolumn{1}{c}{Overall} & \multicolumn{1}{c}{Hurdle} & \multicolumn{1}{c}{Overhang} & \multicolumn{1}{c}{Box} & \multicolumn{1}{c}{Overall} \\
\midrule
PHP & \scriptsize 1,605.30 & \comparisonstat{\textbf{100.00}}{0.00} & \comparisonstat{100.00}{0.00} & \comparisonstat{\textbf{100.00}}{0.00} & \comparisonstat{49.15}{3.94}\enspace\comparisoncount{1.42}{0.06} & \comparisonstat{80.74}{6.20} & \comparisonstat{54.99}{3.61} & \comparisonstat{30.08}{5.37} & \comparisonstat{0.00}{0.00}\enspace\comparisoncount{0.82}{0.06} \\
MGMT & \scriptsize 181.94 & \comparisonstat{99.48}{0.90} & \comparisonstat{99.48}{0.90} & \comparisonstat{0.00}{0.00} & \comparisonstat{5.25}{1.04}\enspace\comparisoncount{0.61}{0.01} & \comparisonstat{91.81}{3.07} & \comparisonstat{82.81}{5.55} & \comparisonstat{8.21}{0.85} & \comparisonstat{0.00}{0.00}\enspace\comparisoncount{0.47}{0.08} \\
GfR & \scriptsize 23.3 & \comparisonstat{79.69}{15.62} & \comparisonstat{100.00}{0.00} & \comparisonstat{15.62}{27.06} & \comparisonstat{24.71}{11.97}\enspace\comparisoncount{1.00}{0.23} & \comparisonstat{93.18}{2.72} & \comparisonstat{97.05}{1.61} & \comparisonstat{23.82}{9.87} & \comparisonstat{0.03}{0.02}\enspace\comparisoncount{1.28}{0.15} \\
\textbf{Ours} & \scriptsize 23.3 & \comparisonstat{99.48}{0.90} & \comparisonstat{\textbf{100.00}}{0.00} & \comparisonstat{99.48}{0.90} & \comparisonstat{\textbf{99.23}}{0.24}\enspace\comparisoncount{1.99}{0.00} & \comparisonstat{\textbf{99.49}}{0.25} & \comparisonstat{\textbf{99.89}}{0.06} & \comparisonstat{\textbf{97.51}}{0.76} & \comparisonstat{\textbf{91.57}}{1.53}\enspace\comparisoncount{9.56}{0.06} \\
\bottomrule
\end{tabular*}
\par\smallskip
\begin{minipage}{\textwidth}\scriptsize\raggedright
All methods use the same five human motion clips (23.3\,s). PHP expands the training data through motion matching and MGMT by kinematically adapting motions to different obstacle geometries.
We report SR (\%) and, in parentheses, the mean number of obstacles traversed. Values are means $\pm$ standard deviations across three training seeds.
\end{minipage}\par

\end{table*}

\subsection{Obstacle-Course Curriculum}
\label{sec:method_curriculum}

To train the policy to handle obstacle configurations not covered by the human motion clips, we progressively diversify the training environments. We begin with individual obstacles whose geometries match those shown in the clips. We then vary their height, length, and orientation to encourage adaptation to different geometries. In the final stage, we add courses containing three or four obstacles of different types, with randomized geometries, order, and spacing, so the policy can learn transitions between successive obstacles. We advance the curriculum when the policy reaches a prescribed success rate, with success defined as avoiding physical failure and being in the goal region when the time limit expires ($d_T\leq d_{\mathrm{tol}}$).

\par\endgroup

\begin{figure*}[!t]
\centering
\setlength{\abovecaptionskip}{2pt}
\begingroup
\setlength{\unitlength}{\textwidth}
\newcommand{\qualimage}[2]{%
  \makebox[#1\textwidth][c]{\scalebox{0.96}{%
    \includegraphics[width=#1\textwidth,trim=#2,clip]{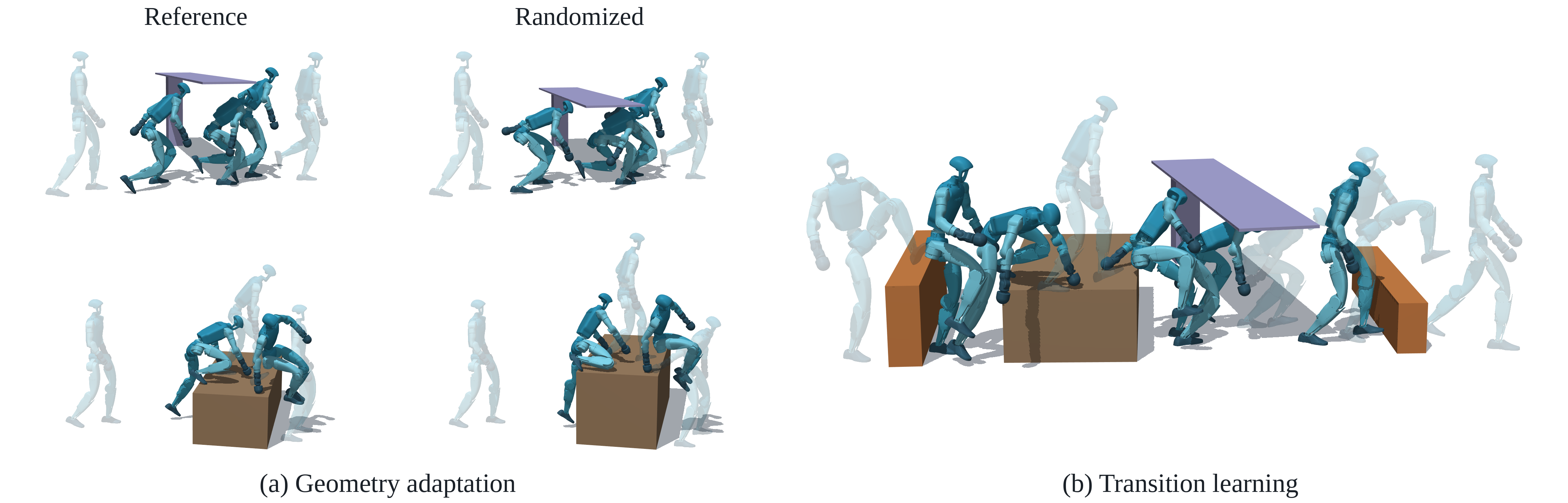}}}}
\begin{picture}(1,0.192)
\put(0.004,0.048){\qualimage{0.115}{475bp 136bp 3650bp 675bp}}
\put(0.129,0.048){\qualimage{0.115}{1630bp 136bp 2495bp 675bp}}
\put(0.0615,0.036){\makebox(0,0){\footnotesize Reference}}
\put(0.1865,0.036){\makebox(0,0){\footnotesize Randomized}}
\put(0.267,0.063){\qualimage{0.143}{330bp 895bp 3665bp 132bp}}
\put(0.429,0.063){\qualimage{0.143}{1470bp 895bp 2525bp 132bp}}
\put(0.3385,0.036){\makebox(0,0){\footnotesize Reference}}
\put(0.5005,0.036){\makebox(0,0){\footnotesize Randomized}}
\put(0.597,0.029){\qualimage{0.403}{2360bp 376bp 100bp 260bp}}
\put(0.254,0.022){\color{black!40}\rule{0.4pt}{0.167\textwidth}}
\put(0.589,0.000){\color{black!50}\rule{0.4pt}{0.189\textwidth}}
\put(0.000,0.022){\color{black!50}\rule{\textwidth}{0.4pt}}
\put(0.2885,0.009){\makebox(0,0){\small (a) Geometry adaptation}}
\put(0.7985,0.009){\makebox(0,0){\small (b) Transitions between obstacles}}
\end{picture}
\endgroup
\caption{Qualitative examples of obstacle traversal with DOTS. (a) Box and overhang traversal at reference and randomized geometries. (b) A hurdle--box--overhang--hurdle segment of a successful ten-obstacle rollout.}
\label{fig:new_qualitative}
\par\vspace{\textfloatsep}
\end{figure*}

\par
\section{Experiments}
\label{sec:experiments}

We evaluate DOTS in simulation on the Unitree G1 to address two questions.
\begin{list}{$\bullet$}{\setlength{\leftmargin}{1em}\setlength{\labelsep}{0.4em}\setlength{\topsep}{4pt}\setlength{\itemsep}{4pt}\setlength{\parsep}{0pt}}
\item \textbf{Q1: Given the same small set of human motion clips, can DOTS traverse obstacle courses more reliably than existing methods when the obstacle configurations are not covered by those clips?}
\item \textbf{Q2: How do demonstrations, the style reward, and RSDR contribute to learning the traversal policy?}
\end{list}
DOTS, its variants, and all three baselines start from the same five human motion clips retargeted to the G1.
The clips show walking, hurdle crossing, crouching under an overhang, box ascent, and box descent.
Each obstacle maneuver is demonstrated at a single geometry, and none of the clips shows a transition between obstacles.

\subsection{Comparison with Existing Methods}
\label{sec:exp_comparison}

\textbf{Experiment setup.} To address Q1, we evaluate DOTS and the three baselines on ten-obstacle courses ($N=10$ in Table~\ref{tab:new_comparison}) with geometries and arrangements not covered by the human motion clips.
We generate 100 such courses, each containing hurdles, overhangs, and boxes in random order, with heights, lengths, yaw angles, and spacing sampled uniformly from the ranges in Table~\ref{tab:experiment_settings}.
On these courses, the robot must both adapt individual maneuvers to new geometries and connect them as obstacle order and spacing vary (Fig.~\ref{fig:new_qualitative}).
We therefore evaluate each method on shorter courses with one or two obstacles to assess these capabilities separately.

To assess \emph{geometry adaptation}, we test each method on individual obstacles ($N=1$) both with the geometry shown in the corresponding clip (\emph{reference}) and with variations in height, length, and yaw (\emph{randomized}).
In the randomized setting, we select five evenly spaced values for each parameter within its range in Table~\ref{tab:experiment_settings} and test all \mbox{$5\times5\times5$} combinations for each obstacle type.
Some of these geometries are compatible with the demonstrated motion, while others require the robot to adjust its hand and foot placement to perform the same maneuver without unintended collisions.
To isolate \emph{transitions between obstacles}, we test every ordered pair of obstacle types ($N=2$), allowing the same type to appear twice.
For each pair, we keep both obstacles at their reference geometries and vary the spacing from 0.5 to 1.0\,m in 0.1\,m increments.

Across all settings, we initialize the robot in front of the first obstacle and report results from 64 trials per course for each of three training seeds.

\begin{table}[!t]
\centering
\caption{Reference geometry and randomization ranges}
\label{tab:experiment_settings}
\footnotesize
\setlength{\tabcolsep}{3pt}
\renewcommand{\arraystretch}{1.12}
\begin{tabular*}{\columnwidth}{@{\extracolsep{\fill}}llcc@{}}
\toprule
Obstacle & Parameter & Reference & Randomized \\
\midrule
Hurdle & Height (m) & \scriptsize 0.50 & \scriptsize 0.30--0.55 \\
& Length (m) & \scriptsize 0.10 & \scriptsize 0.10--0.25 \\
\addlinespace[2pt]
Overhang & Height (m) & \scriptsize 1.01 & \scriptsize 0.80--1.10 \\
& Length (m) & \scriptsize 0.50 & \scriptsize 0.30--0.80 \\
\addlinespace[2pt]
Box & Height (m) & \scriptsize 0.50 & \scriptsize 0.40--0.70 \\
& Length (m) & \scriptsize 0.70\textsuperscript{\ensuremath{\dagger}} & \scriptsize 0.50--1.00 \\
\midrule
\multicolumn{2}{@{}l}{Yaw ($^\circ$)} & \scriptsize 0 & \scriptsize $\pm 10$ \\
\multicolumn{2}{@{}l}{Obstacle spacing (m)} & \scriptsize 0.50--1.00 & \scriptsize 0.50--1.00 \\
\bottomrule
\end{tabular*}
\par\smallskip
\begin{minipage}{\columnwidth}\scriptsize\raggedright
\textsuperscript{\ensuremath{\dagger}}PHP uses a reference box length of 0.85\,m to fit its reference trajectory.
\end{minipage}\par

\end{table}

\textbf{Metrics.} We measure the \textit{success rate (SR)} as the percentage of trials in which the robot reaches the destination beyond the last obstacle.
To capture how far the robot progresses on courses with $N>1$, we also report the \textit{mean number of obstacles traversed} consecutively from the start of a trial.

\textbf{Baselines.} We compare DOTS with PHP~\cite{wu2026php}, MGMT~\cite{zhang2026mgmt}, and GfR~\cite{wang2026generalizing}, three state-of-the-art methods that differ in how they use human motion clips for obstacle traversal.

For PHP, we use motion matching to construct reference trajectories for single- and two-obstacle courses by varying the duration of the walking segments before and after each maneuver.
Using PHP's public implementation\footnote{\scriptsize\urlstyle{same}\url{https://github.com/amazon-far/php_parkour}}, we train expert policies to track these trajectories and distill them into a single policy for evaluation.

We reimplemented MGMT for the G1 using PARC~\cite{xu2025parc}\footnote{\scriptsize\urlstyle{same}\url{https://github.com/mshoe/PARC}} because no public implementation was available.
We pretrain the motion generator and tracker on motions augmented for different obstacle geometries and then fine-tune only the tracker via RL on the same terrain used to train DOTS.
At test time, the tracker follows terrain-conditioned reference motions generated online.

In GfR, we train one policy per human motion clip and use a finite-state machine (FSM) to switch between policies during evaluation on successive obstacles ($N>1$), following the public implementation\footnote{\scriptsize\urlstyle{same}\url{https://github.com/jiashunwang/Hybrid-Motion-Imitation}}.

\begin{figure}[t]
\centering
\begingroup
\def\heatfile{figures/single-obstacle-heatmap.png}
\setlength{\unitlength}{\dimexpr\columnwidth/1040\relax}
\fontsize{6.25}{7.25}\selectfont
\begin{picture}(1040,405)
\put(145,224){\includegraphics[viewport=145bp 344bp 936bp 534bp,clip,width=791\unitlength,height=144\unitlength]{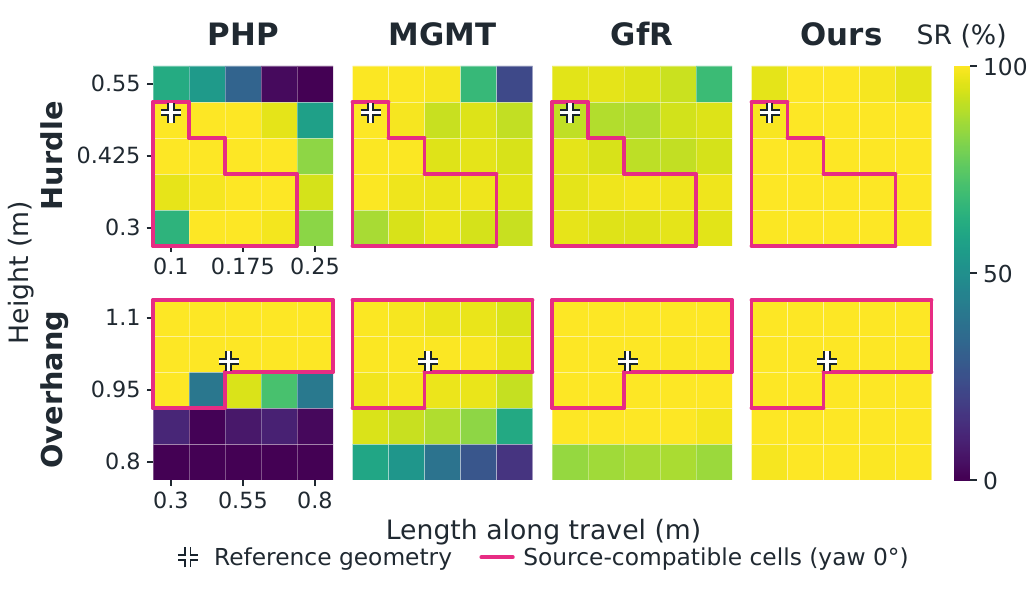}}
\put(145,42){\includegraphics[viewport=145bp 110bp 936bp 302bp,clip,width=791\unitlength,height=146\unitlength]{\heatfile}}
\put(951,45){\includegraphics[viewport=951bp 114bp 979bp 534bp,clip,width=28\unitlength,height=323\unitlength]{\heatfile}}
\put(243,388){\makebox(0,0){\scriptsize\bfseries PHP}}
\put(442,388){\makebox(0,0){\scriptsize\bfseries MGMT}}
\put(641,388){\makebox(0,0){\scriptsize\bfseries GfR}}
\put(841,388){\makebox(0,0){\scriptsize\bfseries Ours}}
\put(985,388){\makebox(0,0){SR (\%)}}
\put(16,205){\makebox(0,0){\rotatebox{90}{\scriptsize Height (m)}}}
\put(51,297){\makebox(0,0){\rotatebox{90}{\scriptsize\bfseries Hurdle}}}
\put(51,116){\makebox(0,0){\rotatebox{90}{\scriptsize\bfseries Overhang}}}
\put(138,352){\makebox(0,0)[r]{0.55}}
\put(138,243){\makebox(0,0)[r]{0.30}}
\put(138,171){\makebox(0,0)[r]{1.10}}
\put(138,61){\makebox(0,0)[r]{0.80}}
\put(171,206){\makebox(0,0){0.10}}
\put(315,206){\makebox(0,0){0.25}}
\put(171,23){\makebox(0,0){0.30}}
\put(315,23){\makebox(0,0){0.80}}
\put(542,23){\makebox(0,0){\scriptsize Length along travel (m)}}
\put(987,366){\makebox(0,0)[l]{100}}
\put(987,47){\makebox(0,0)[l]{0}}
\end{picture}\par
\noindent
\raisebox{-0.27ex}{\includegraphics[viewport=175bp 28bp 201bp 52bp,clip,width=5.8pt]{\heatfile}}%
\enspace Reference geometry\qquad
\raisebox{0.20ex}{\includegraphics[viewport=477bp 36bp 518bp 44bp,clip,width=9pt]{\heatfile}}%
\enspace Demonstration-compatible geometry (yaw {\scriptsize $0^\circ$})\par
\endgroup
\caption{Effect of obstacle geometry on traversal success. For randomized hurdles and overhangs ($N=1$), the heatmaps break down the success rates in Table~\ref{tab:new_comparison} by obstacle height and length. Pink outlines indicate where the demonstrated motion provides sufficient clearance at zero yaw.}
\label{fig:single_geometry}
\end{figure}

\textbf{Experimental results.} DOTS traverses obstacle courses more reliably than all three baselines when the geometries and arrangements are not covered by the human motion clips (Table~\ref{tab:new_comparison}).
On randomized ten-obstacle courses, DOTS achieves a success rate of 91.57\%, compared with 0.03\% for GfR, the best-performing baseline.
On average, the robot traverses more than nine of the ten obstacles with DOTS but fewer than two with any baseline.
To investigate this performance gap, we examine the results on shorter courses that test geometry adaptation and transitions between obstacles separately.

\begin{table*}[!t]
\centering
\caption{Component ablations at the reference geometries}
\label{tab:new_ablation}
\footnotesize
\setlength{\tabcolsep}{3pt}
\renewcommand{\arraystretch}{1.13}
\newcommand{\ablationstat}[2]{\mbox{\scriptsize #1\,{\fontsize{6}{7}\selectfont $\pm$#2}}}
\begin{tabular*}{\textwidth}{@{\extracolsep{\fill}}lrc rc rc@{}}
\toprule
& \multicolumn{2}{c}{Hurdle} & \multicolumn{2}{c}{Overhang} & \multicolumn{2}{c}{Box} \\
\cmidrule(lr){2-3}\cmidrule(lr){4-5}\cmidrule(l){6-7}
Variant & SR (\%) $\uparrow$ & DTW (rad) $\downarrow$ & SR (\%) $\uparrow$ & DTW (rad) $\downarrow$ & SR (\%) $\uparrow$ & DTW (rad) $\downarrow$ \\
\midrule
w/o style reward & \ablationstat{100.00}{0.00} & \ablationstat{0.1779}{0.0502} & \ablationstat{100.00}{0.00} & \ablationstat{0.1577}{0.0378} & \ablationstat{97.40}{3.25} & \ablationstat{0.2634}{0.0133} \\
w/o demonstrations & \ablationstat{0.00}{0.00} & \scriptsize --- & \ablationstat{0.00}{0.00} & \scriptsize --- & \ablationstat{0.00}{0.00} & \scriptsize --- \\
w/o RSDR & \ablationstat{67.19}{55.49} & \ablationstat{0.2172}{0.0334} & \ablationstat{97.40}{4.51} & \ablationstat{0.1836}{0.0122} & \ablationstat{83.33}{18.11} & \ablationstat{0.2272}{0.0246} \\
Ours & \ablationstat{\textbf{100.00}}{0.00} & \ablationstat{\textbf{0.0709}}{0.0025} & \ablationstat{\textbf{100.00}}{0.00} & \ablationstat{\textbf{0.0783}}{0.0066} & \ablationstat{\textbf{99.48}}{0.90} & \ablationstat{\textbf{0.1133}}{0.0052} \\
\bottomrule
\end{tabular*}
\par\smallskip
\begin{minipage}{\textwidth}\scriptsize\raggedright
Values are means $\pm$ standard deviations across three training seeds after 60k updates. DTW uses successful trials only and considers each demonstrated motion and its left--right mirrored counterpart. For boxes, we average the distances for ascent and descent. Dashes indicate no successful trials. Arrows indicate the preferred direction.
\end{minipage}\par

\end{table*}

\textit{Geometry adaptation.} For individual hurdles and overhangs ($N=1$), all four methods achieve high success rates at the reference geometries (Table~\ref{tab:new_comparison}).
As height and length vary, DOTS maintains these rates across the full range tested, including geometries that the demonstrated motions cannot clear (Fig.~\ref{fig:single_geometry}).
Since it does not track a fixed trajectory, the policy can adjust the robot's posture and contact timing under the guidance of demonstrations and the learned style reward, as illustrated in Fig.~\ref{fig:new_qualitative}(a).
MGMT and GfR also maintain high success rates over much of this range, relying on terrain-conditioned reference motions and goal-driven RL, respectively, to make similar adjustments.
PHP, by contrast, tracks a reference motion tied to the demonstrated geometry and is therefore brittle outside the demonstration-compatible regions in Fig.~\ref{fig:single_geometry}.

\textit{Transitions between obstacles.} On two-obstacle courses at the reference geometries ($N=2$), DOTS achieves a success rate of 99.23\%, more than twice that of PHP, the strongest baseline (Table~\ref{tab:new_comparison}).
Despite their ability to adapt individual maneuvers, MGMT and GfR achieve success rates below 25\% when required to connect them, even on a single box where ascent and descent are demonstrated separately.
During evaluation, we observe failures when GfR's FSM switches policies, as the robot's state can fall outside the next policy's initial state distribution.
With MGMT, failures occur when the generator produces discontinuous motion commands that the tracker cannot follow.
We hypothesize that the lack of transitions in our five clips limited the generator's ability to produce commands that smoothly connect successive maneuvers.
The wider range of human motions used in the original study~\cite{zhang2026mgmt} may have helped the generator learn these transitions.
PHP handles transitions more reliably than either method because motion matching combines compatible clip segments into reference trajectories for the policy to track.
With only one walking clip, however, PHP struggles to adjust stride length and maneuver timing as obstacle spacing varies~\cite{wu2026php}.
By contrast, DOTS learns to make these adjustments through interaction with the environment.
Since a single policy is trained to complete the entire course, the robot learns to prepare for the next maneuver while completing the current one, as illustrated in Fig.~\ref{fig:new_qualitative}(b), where it begins lowering its torso for the overhang while still recovering from the box descent.

\subsection{Contributions of the Components}
\label{sec:exp_components}

\textbf{Experiment setup.} To address Q2, we evaluate DOTS and its variants on individual obstacles at their reference geometries ($N=1$, Table~\ref{tab:experiment_settings}), since a single obstacle is sufficient to test whether demonstrations help the policy discover the movements needed for traversal.
Using the geometry shown in each clip also allows us to assess the effect of the style reward by directly comparing the learned and demonstrated movements.
We repeat the evaluation across three training seeds to compare learning stability.
All variants use the same human motion clips, initial states, success criterion, and training budget.

\textbf{Metrics.} We measure the \textit{success rate (SR)} as defined in Sec.~\ref{sec:exp_comparison}.
To assess motion similarity, we use \textit{dynamic time warping (DTW)}~\cite{sakoe1978dtw} to find the segment of each successful rollout that best matches the demonstrated joint-angle sequence.
We average the resulting DTW distances over successful trials.

\textbf{Baselines.} We compare DOTS with variants that omit the style reward, exclude demonstrations from the replay buffer, or disable RSDR. The w/o RSDR variant also learns goal-reaching returns from demonstrations, which provide neither the distance to the destination nor the remaining episode time. To supply this missing context, we assign each sampled demonstration segment a random virtual destination and remaining episode time, then recompute its goal-reaching rewards from the recorded state--action trajectory.

\begin{figure}[!t]
\centering
\begingroup
\setlength{\tabcolsep}{1pt}
\begin{tabular}{@{}cc@{\hspace{6pt}}cc@{}}
\multicolumn{2}{c}{\footnotesize w/o style reward} & \multicolumn{2}{c}{\footnotesize Ours} \\
\cmidrule(lr){1-2}\cmidrule(lr){3-4}
\includegraphics[width=0.225\columnwidth]{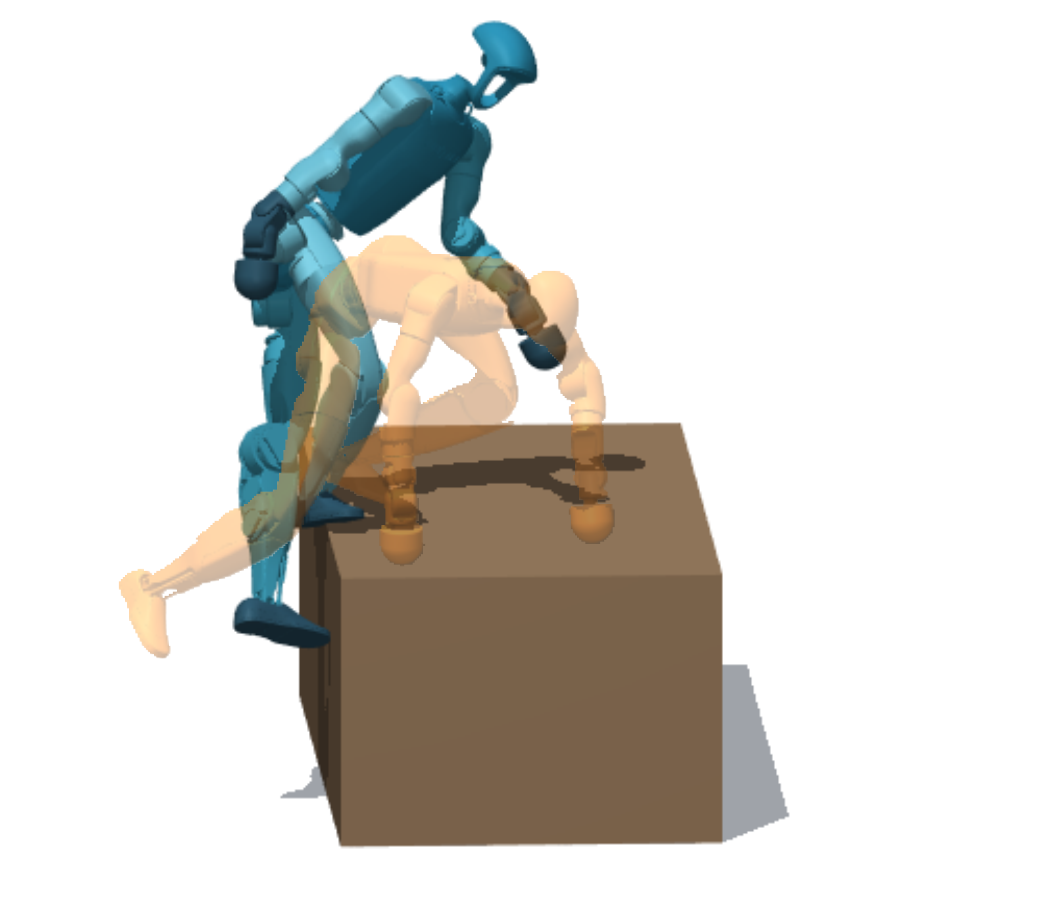} &
\includegraphics[width=0.225\columnwidth]{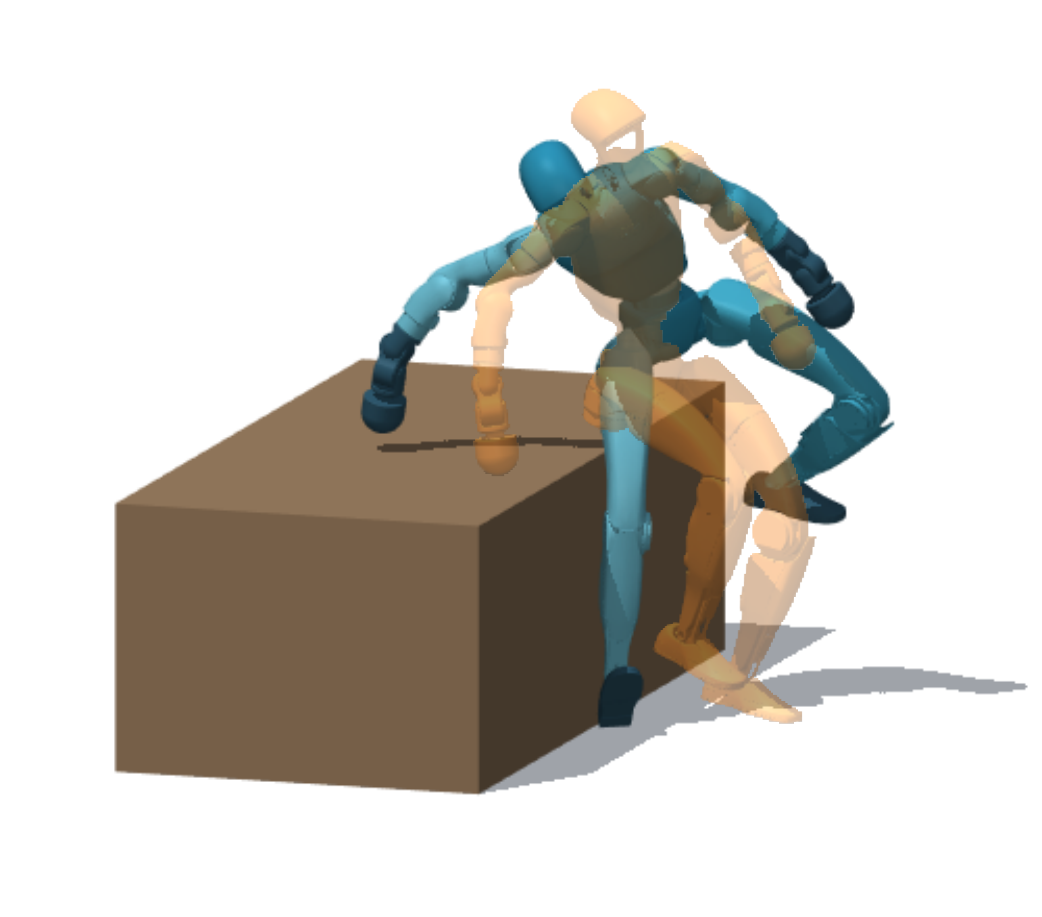} &
\includegraphics[width=0.225\columnwidth]{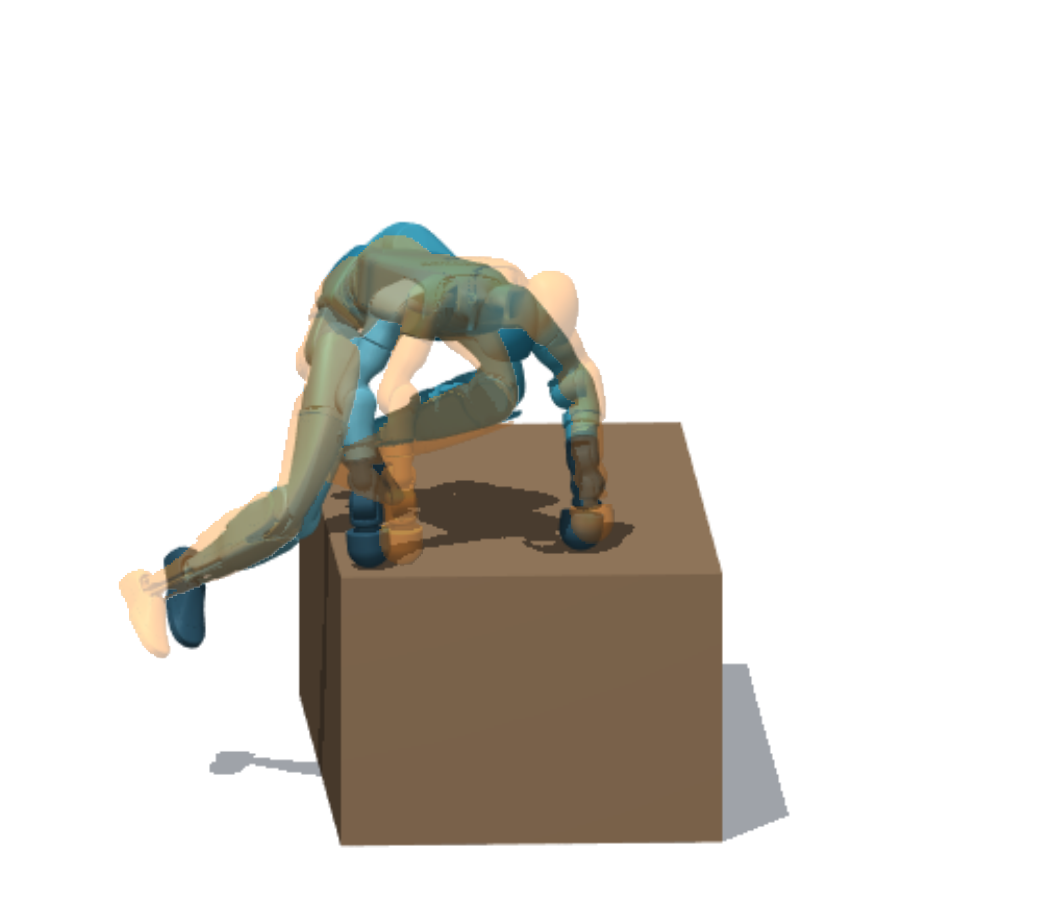} &
\includegraphics[width=0.225\columnwidth]{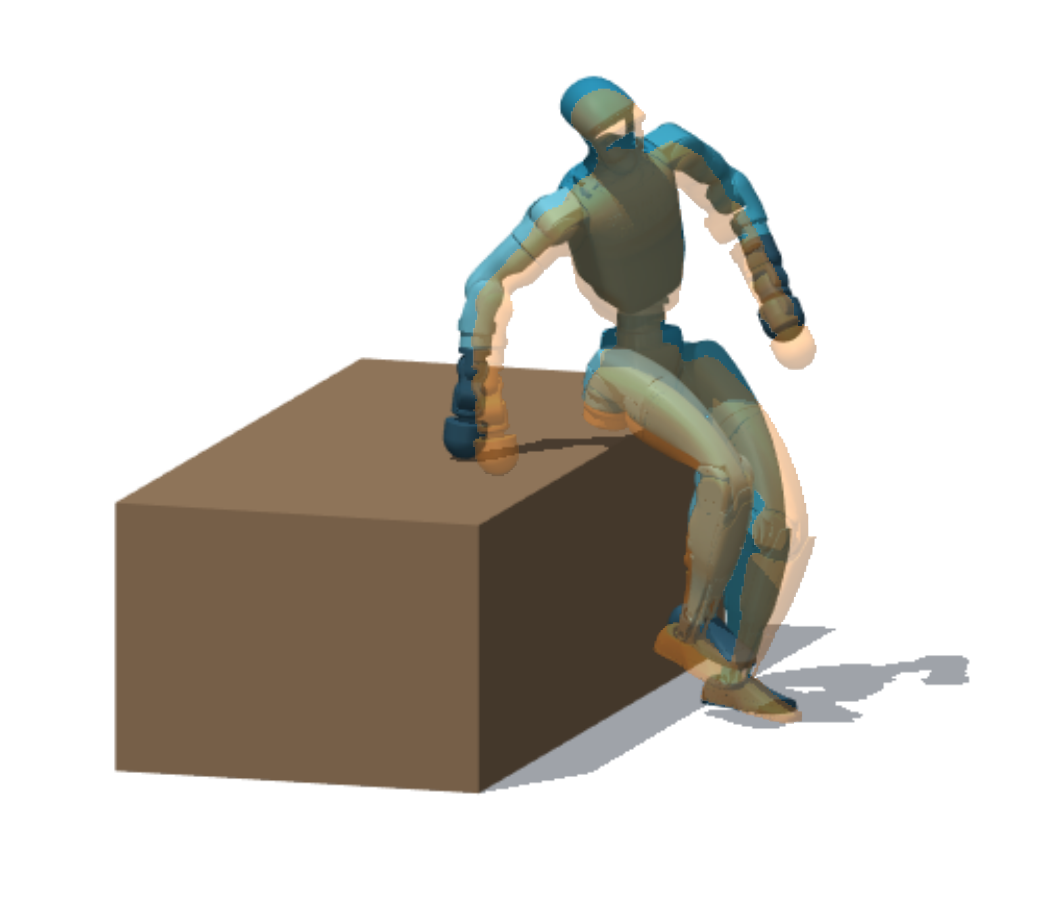} \\
\end{tabular}
\endgroup
\caption{Effect of the style reward on box traversal. We overlay the demonstrated poses (translucent orange) on those from policy rollouts (blue).}
\label{fig:style_ablation}
\end{figure}

\textbf{Experimental results.} Without demonstrations in the replay buffer, the policy does not learn to traverse any of the three obstacle types within the training budget (Table~\ref{tab:new_ablation}).
Demonstrations guide exploration by providing examples of successful movements that the policy would otherwise have to discover through trial and error.

Removing the style reward has little effect on success rates but increases the DTW distance for all three obstacle types (Table~\ref{tab:new_ablation}).
In Fig.~\ref{fig:style_ablation}, for example, the robot trained with demonstrations but without the style reward still traverses the box, yet its ascent and descent differ from the demonstrated movements.
However, the learned style reward reduces these differences without requiring a hand-designed reward for each maneuver.

\begin{figure}[!ht]
\centering
\includegraphics[width=\columnwidth]{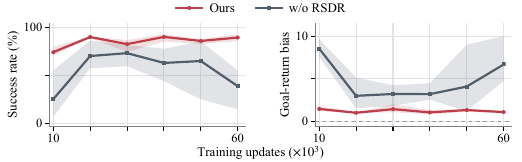}
\caption{Effect of RSDR on training stability. The plots show success rate (left) and goal-return bias (right) on four-obstacle courses. Lines show means and shaded bands show ranges across three training seeds.}
\label{fig:rsdr_learning}
\end{figure}

Removing RSDR lowers the mean success rate and increases variability across training seeds (Table~\ref{tab:new_ablation}).
With RSDR, the goal-reaching head $Q_g$ learns from online experience alone, whereas without RSDR it also learns from demonstrations.
To assess how demonstrations affect $Q_g$'s predictions, we measure \textit{goal-return bias} alongside traversal success on four-obstacle courses ($N=4$), the longest in the training curriculum.
The bias is the mean difference \mbox{$Q_g-\sum_t\gamma_g^t w_g r_t^g$} between predicted and observed goal-reaching returns for the same initial state--action pairs, with positive values indicating overestimation.
As shown in Fig.~\ref{fig:rsdr_learning}, DOTS maintains high success rates and a relatively small, stable bias throughout training.
Without RSDR, the success rate initially rises but then drops sharply as $Q_g$ increasingly overestimates goal-reaching returns.
Since actor updates can reinforce suboptimal actions that the critic overvalues~\cite{haarnoja2018sac,fujimoto2018addressing}, this pattern suggests that overestimation contributed to the training instability observed across seeds (Table~\ref{tab:new_ablation}).

\section{LIMITATIONS}
\label{sec:limitations}

Our evaluation is limited to variations of the obstacle types shown in the human motion clips. Generalization to new obstacle types and geometries beyond the training ranges remains unexplored. Real-world experiments are also needed to assess robustness to perception errors and differences in contact dynamics.

\section{CONCLUSION}
\label{sec:conclusion}

We presented DOTS, an off-policy reinforcement learning framework for humanoid obstacle course traversal. Using five human motion clips totaling 23.3\,s, we trained a single whole-body policy for the Unitree G1. Through interaction with the environment, the policy learned to adapt individual maneuvers to new obstacle geometries and to transition between successive obstacles without augmenting or composing reference motions. In simulation, DOTS achieved a success rate of 91.57\% on ten-obstacle courses with geometries and arrangements not covered by these clips.

\balance


\begin{thebibliography}{10}
\providecommand{\url}[1]{#1}
\csname url@samestyle\endcsname
\providecommand{\newblock}{\relax}
\providecommand{\bibinfo}[2]{#2}
\providecommand{\BIBentrySTDinterwordspacing}{\spaceskip=0pt\relax}
\providecommand{\BIBentryALTinterwordstretchfactor}{4}
\providecommand{\BIBentryALTinterwordspacing}{\spaceskip=\fontdimen2\font plus
\BIBentryALTinterwordstretchfactor\fontdimen3\font minus \fontdimen4\font\relax}
\providecommand{\BIBforeignlanguage}[2]{{%
\expandafter\ifx\csname l@#1\endcsname\relax
\typeout{** WARNING: IEEEtran.bst: No hyphenation pattern has been}%
\typeout{** loaded for the language `#1'. Using the pattern for}%
\typeout{** the default language instead.}%
\else
\language=\csname l@#1\endcsname
\fi
#2}}
\providecommand{\BIBdecl}{\relax}
\BIBdecl

\bibitem{zhuang2025parkour}
Z.~Zhuang, S.~Yao, and H.~Zhao, ``Humanoid parkour learning,'' in \emph{Proc. 8th Conf. Robot Learn.}, ser. PMLR, vol. 270, 2025, pp. 1975--1991.

\bibitem{peng2018deepmimic}
X.~B. Peng, P.~Abbeel, S.~Levine, and M.~van~de Panne, ``{DeepMimic}: Example-guided deep reinforcement learning of physics-based character skills,'' \emph{ACM Trans. Graph.}, vol.~37, no.~4, pp. 143:1--143:14, Aug. 2018.

\bibitem{zhuang2026deepwholebodyparkour}
Z.~Zhuang, S.~Zhu, M.~Zhao, and H.~Zhao, ``Deep whole-body parkour,'' 2026, {arXiv}:2601.07701.

\bibitem{zhang2026mgmt}
Z.~Zhang \emph{et~al.}, ``Learning whole-body humanoid locomotion via motion generation and motion tracking,'' \emph{IEEE Robot. Autom. Lett.}, vol.~11, no.~9, pp. 10\,194--10\,201, Sep. 2026.

\bibitem{wu2026php}
Z.~Wu \emph{et~al.}, ``Perceptive humanoid parkour: Chaining dynamic human skills via motion matching,'' in \emph{Proc. Robot. Sci. Syst.}, Sydney, Australia, 2026.

\bibitem{chen2026llp}
H.~Chen \emph{et~al.}, ``Light-loco-parkour: Versatile perceptive whole-body locomotion via multi-skill distillation,'' 2026, {arXiv}:2608.02653.

\bibitem{yang2025omniretarget}
L.~Yang \emph{et~al.}, ``{OmniRetarget}: Interaction-preserving data generation for humanoid whole-body loco-manipulation and scene interaction,'' in \emph{Proc. IEEE Int. Conf. Robot. Autom.}, 2026, pp. 11\,691--11\,698.

\bibitem{liu2012terrain}
L.~Liu, K.~Yin, M.~van~de Panne, and B.~Guo, ``Terrain runner: Control, parameterization, composition, and planning for highly dynamic motions,'' \emph{ACM Trans. Graph.}, vol.~31, no.~6, pp. 154:1--154:10, Nov. 2012.

\bibitem{vecerik2017leveraging}
M.~Ve{\v{c}}er{\'{\i}}k \emph{et~al.}, ``Leveraging demonstrations for deep reinforcement learning on robotics problems with sparse rewards,'' 2017, {arXiv}:1707.08817.

\bibitem{zhang2025wococo}
C.~Zhang, W.~Xiao, T.~He, and G.~Shi, ``{WoCoCo}: Learning whole-body humanoid control with sequential contacts,'' in \emph{Proc. 8th Conf. Robot Learn.}, ser. PMLR, vol. 270, 2025, pp. 455--472.

\bibitem{wang2026apex}
Y.~Wang \emph{et~al.}, ``{APEX}: Learning adaptive high-platform traversal for humanoid robots,'' 2026, {arXiv}:2602.11143.

\bibitem{peng2021amp}
X.~B. Peng, Z.~Ma, P.~Abbeel, S.~Levine, and A.~Kanazawa, ``{AMP}: Adversarial motion priors for stylized physics-based character control,'' \emph{ACM Trans. Graph.}, vol.~40, no.~4, pp. 144:1--144:20, Aug. 2021.

\bibitem{escontrela2022amp}
A.~Escontrela \emph{et~al.}, ``Adversarial motion priors make good substitutes for complex reward functions,'' in \emph{Proc. IEEE/RSJ Int. Conf. Intell. Robots Syst.}, 2022, pp. 25--32.

\bibitem{ho2020ddpm}
J.~Ho, A.~Jain, and P.~Abbeel, ``Denoising diffusion probabilistic models,'' in \emph{Adv. Neural Inf. Process. Syst.}, vol.~33, 2020, pp. 6840--6851.

\bibitem{mu2026smp}
Y.~Mu \emph{et~al.}, ``{SMP}: Reusable score-matching motion priors for physics-based character control,'' \emph{ACM Trans. Graph.}, vol.~45, no.~4, pp. 84:1--84:21, Jul. 2026.

\bibitem{rudin2022advanced}
N.~Rudin, D.~Hoeller, M.~Bjelonic, and M.~Hutter, ``Advanced skills by learning locomotion and local navigation end-to-end,'' in \emph{Proc. IEEE/RSJ Int. Conf. Intell. Robots Syst.}, 2022, pp. 2497--2503.

\bibitem{wang2026generalizing}
J.~Wang, M.~E. Mungai, H.~Li, J.~P. Sleiman, J.~K. Hodgins, and F.~Farshidian, ``Generalizing from references using a multi-task reference and goal-driven {RL} framework,'' in \emph{Proc. Robot. Sci. Syst.}, Sydney, Australia, 2026.

\bibitem{xu2025parc}
M.~Xu, Y.~Shi, K.~Yin, and X.~B. Peng, ``{PARC}: Physics-based augmentation with reinforcement learning for character controllers,'' in \emph{Proc. ACM SIGGRAPH Conf. Papers}, 2025, pp. 131:1--131:11.

\bibitem{ma2026passage}
Y.~Ma \emph{et~al.}, ``{PASSAGE}: Scaling scene-aligned motion learning for perceptive humanoid traversal in cluttered environments,'' 2026, {arXiv}:2609.18732.

\bibitem{olkin2026gti}
Z.~Olkin, W.~D. Compton, and A.~D. Ames, ``Generate, track, improve: Perceptive multi-skill humanoid locomotion with {RL}-fine-tuned motion generators,'' 2026, {arXiv}:2609.31577.

\bibitem{wang2026hil}
J.~Wang \emph{et~al.}, ``{HIL}: Hybrid imitation learning for dynamic athletic control,'' \emph{ACM Trans. Graph.}, vol.~46, no.~2, pp. 1--16, Apr. 2027.

\bibitem{he2026acp}
J.~He \emph{et~al.}, ``Humanoid mobility via attention-based contacts,'' 2026, {arXiv}:2610.31608.

\bibitem{sun2026terrain}
C.~Sun, Y.~Lyu, Z.~Li, S.~Zhang, Z.~Dong, and W.~Cui, ``Terrain-indexed motion priors and geometric support for extreme humanoid parkour,'' 2026, {arXiv}:2611.08056.

\bibitem{wang2026afp}
H.~Wang \emph{et~al.}, ``Beyond motion priors: Adversarial force priors for generalizable humanoid parkour,'' 2026, {arXiv}:2612.07133.

\bibitem{ball2023rlpd}
P.~J. Ball, L.~Smith, I.~Kostrikov, and S.~Levine, ``Efficient online reinforcement learning with offline data,'' in \emph{Proc. 40th Int. Conf. Mach. Learn.}, ser. PMLR, vol. 202, 2023, pp. 1577--1594.

\bibitem{schuck2026learning}
M.~Schuck \emph{et~al.}, ``Learning loco-manipulation from {SMPC} demonstrations with sparse offline-to-online {RL},'' in \emph{Proc. Conf. Robot Learn.}, 2026.

\bibitem{xing2026mpc}
R.~Xing, S.~Ree, and B.~Plancher, ``{MPC}-injection: Biasing off-policy locomotion {RL} toward controller-induced behavior basins,'' in \emph{Proc. Conf. Robot Learn.}, 2026, arXiv:2606.26392.

\bibitem{yu2022unlabeled}
T.~Yu, A.~Kumar, Y.~Chebotar, K.~Hausman, C.~Finn, and S.~Levine, ``How to leverage unlabeled data in offline reinforcement learning,'' in \emph{Proc. 39th Int. Conf. Mach. Learn.}, ser. PMLR, vol. 162, 2022, pp. 25\,611--25\,635.

\bibitem{li2023unlabeled}
Q.~Li, J.~Zhang, D.~Ghosh, A.~Zhang, and S.~Levine, ``Accelerating exploration with unlabeled prior data,'' in \emph{Adv. Neural Inf. Process. Syst.}, vol.~36, 2023, pp. 67\,434--67\,458.

\bibitem{macglashan2022decomposition}
J.~MacGlashan \emph{et~al.}, ``Value function decomposition for iterative design of reinforcement learning agents,'' in \emph{Adv. Neural Inf. Process. Syst.}, vol.~35, 2022, pp. 12\,001--12\,013.

\bibitem{seo2025fasttd3}
Y.~Seo, C.~Sferrazza, H.~Geng, M.~Nauman, Z.-H. Yin, and P.~Abbeel, ``{FastTD3}: Simple, fast, and capable reinforcement learning for humanoid control,'' 2025, {arXiv}:2505.22642.

\bibitem{haarnoja2018sac}
T.~Haarnoja, A.~Zhou, P.~Abbeel, and S.~Levine, ``Soft actor-critic: Off-policy maximum entropy deep reinforcement learning with a stochastic actor,'' in \emph{Proc. 35th Int. Conf. Mach. Learn.}, ser. PMLR, vol.~80, 2018, pp. 1861--1870.

\bibitem{sakoe1978dtw}
H.~Sakoe and S.~Chiba, ``Dynamic programming algorithm optimization for spoken word recognition,'' \emph{IEEE Trans. Acoust., Speech, Signal Process.}, vol.~26, no.~1, pp. 43--49, Feb. 1978.

\bibitem{fujimoto2018addressing}
\BIBentryALTinterwordspacing
S.~Fujimoto, H.~van Hoof, and D.~Meger, ``Addressing function approximation error in actor-critic methods,'' in \emph{Proc. 35th Int. Conf. Mach. Learn.}, ser. PMLR, vol.~80, 2018, pp. 1587--1596. [Online]. Available: \url{https://proceedings.mlr.press/v80/fujimoto18a.html}
\BIBentrySTDinterwordspacing

\end{thebibliography}
\end{document}